%% file: main.tex
\documentclass[11pt]{cambrian}

\usepackage[most]{tcolorbox}
\usepackage{float}
\usepackage{placeins}
\usepackage[capitalize,noabbrev]{cleveref}
\input{figures/style}

\hypersetup{colorlinks=true,citecolor=jingdongred,linkcolor=JDDark,urlcolor=jingdongred,
  pdftitle={Action-Conditioned Video World Model as a Generalist Robotic Data Platform},
  pdfauthor={Weiyang Jin, Haoyu Wu, Songchun Zhang, Jun-hao Zhuang, Yaowei Li, Zihan Su, Yuming Li, Haoran Li, Xinyu Lian, Xiaoxiao Ma, Sihan Xu, Shuai Liu, Haoyang Huang, Zeyue Xue, Nan Duan, Xihui Liu}}

\newcommand{\roboweb}{\raisebox{-1.5pt}{\includegraphics[height=1.05em]{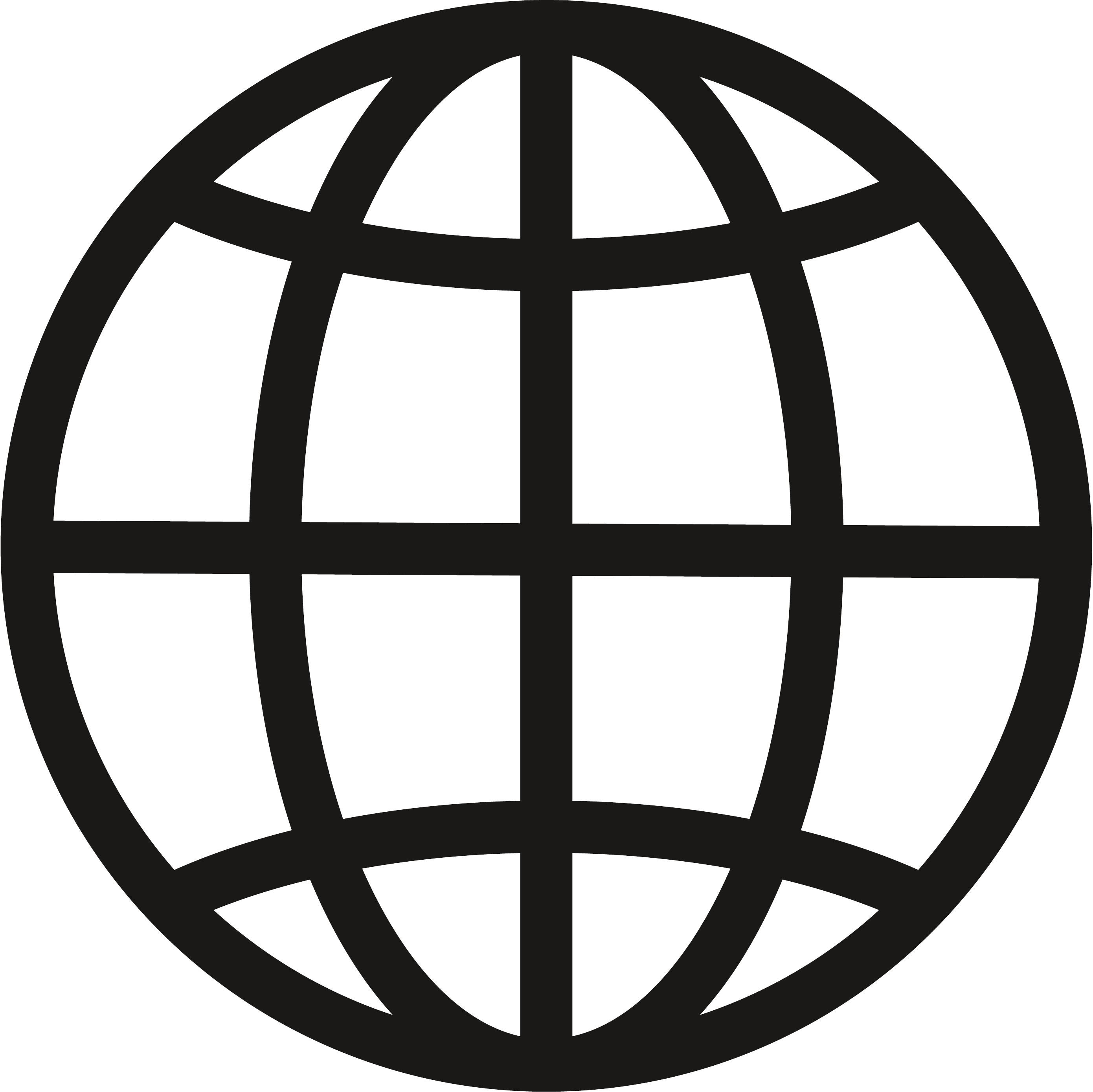}}}
\newcommand{\robogithub}{\raisebox{-1.5pt}{\includegraphics[height=1.05em]{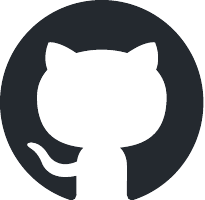}}}
\newcommand{\thinparagraph}[1]{\vspace{0.65em}\noindent\textbf{#1}\enspace}
\fancypagestyle{firststyle}{%
  \fancyhf{}%
  \renewcommand{\headrulewidth}{1pt}%
  \renewcommand{\footrulewidth}{1pt}%
  \renewcommand{\headrule}{\color{gray}\hrule height \headrulewidth width\headwidth \vskip-\headrulewidth}%
  \renewcommand{\footrule}{\textcolor{gray}{\hrule height \footrulewidth width\headwidth}}%
}

\renewcommand\Affilfont{\normalfont\fontsize{9}{11}\selectfont}
\makeatletter
\renewcommand\AB@affilsepx{\protect\\\protect\Affilfont}
\makeatother

\title{Action-Conditioned Video World Model as a\\Generalist Robotic Data Platform}
\author[1]{Weiyang Jin}
\author[1]{Haoyu Wu}
\author[2]{Songchun Zhang}
\author[3]{Jun-hao Zhuang}
\author[3]{Yaowei Li}
\author[3]{Zihan Su}
\author[1]{Yuming Li}
\author[3]{Haoran Li}
\author[1]{Xinyu Lian}
\author[4]{Xiaoxiao Ma}
\author[5]{Sihan Xu}
\author[6]{Shuai Liu}
\author[3]{Haoyang Huang}
\author[3,*]{Zeyue Xue}
\author[3]{Nan Duan}
\author[1]{Xihui Liu}
\affil[1]{The University of Hong Kong}
\affil[2]{The Hong Kong University of Science and Technology}
\affil[3]{Joy Future Academy, JD}
\affil[4]{University of Science and Technology of China}
\affil[5]{University of Michigan}
\affil[6]{Nanyang Technological University}
\affil[*]{Project Leader}
\input{sections/00_abstract}

\begin{document}
\maketitle
\pagestyle{fancy}

\begin{center}
  \vspace{0.25em}
  \renewcommand{\arraystretch}{1.35}
  \setlength{\tabcolsep}{0pt}
  \begin{tabular}{r@{\hspace{0.5em}}l@{\hspace{0.9em}}l}
    \roboweb{} & \textbf{Website} & \url{https://waynejin0918.github.io/echo-roboworld-page}\\
    \robogithub{} & \textbf{Code} & \url{https://github.com/WayneJin0918/Echo-RoboWorld}\\
  \end{tabular}
  \vspace{0.55em}
\end{center}

\input{figures/teaser}
\input{sections/01_introduction}
\input{figures/gallery}
\input{sections/02_related}
\input{sections/03_method}
\input{sections/04_experiments}

\input{sections/05_limitations}
\input{sections/06_conclusion}

\FloatBarrier
\bibliographystyle{plainnat}
\bibliography{roboworld}

\appendix
\input{sections/appendix_protocols}
\FloatBarrier
\input{sections/appendix_extra}

\end{document}

%% file: figures/style.tex
\usepackage{tikz}
\usetikzlibrary{arrows.meta,calc,positioning,fit,backgrounds}
\usepackage{pgfplots}
\pgfplotsset{compat=1.18}

\definecolor{jingdongred}{RGB}{218,41,28}
\colorlet{JDDark}{jingdongred!80!black}
\colorlet{JDTint}{jingdongred!5!white}
\definecolor{JDInk}{HTML}{222830}
\definecolor{JDMuted}{HTML}{555D66}
\definecolor{JDLine}{HTML}{CCD0D4}
\definecolor{JDPale}{HTML}{F4F5F6}

\tikzset{
  jd figure/.style={font=\sffamily\small,text=JDInk,line cap=round,line join=round},
  jd flow/.style={-{Latex[length=1.5mm]},draw=jingdongred,line width=.85pt},
  jd neutral/.style={-{Latex[length=1.5mm]},draw=JDMuted,line width=.75pt},
  jd panel/.style={draw=JDLine,fill=white,rounded corners=2pt},
  jd step/.style={circle,fill=jingdongred,text=white,font=\sffamily\scriptsize\bfseries,inner sep=0pt,minimum size=4mm},
  jd box/.style={draw=JDLine,fill=JDPale,rounded corners=2pt,align=center,inner sep=3pt},
  jd active/.style={jd box,draw=jingdongred,fill=JDTint},
  jd todo/.style={jd active,dashed,text=JDDark,font=\sffamily\scriptsize,minimum height=5mm},
  jd note/.style={font=\sffamily\scriptsize,text=JDMuted,align=center,inner sep=0pt},
  jd tiny/.style={font=\sffamily\tiny,text=JDMuted,align=center,inner sep=0pt},
  jd title/.style={anchor=west,font=\sffamily\small\bfseries,inner sep=0pt},
  jd zone/.style={draw=none,fill=JDPale,rounded corners=3pt},
  jd zonelabel/.style={anchor=north west,font=\sffamily\scriptsize\bfseries,text=JDMuted,inner sep=0pt},
  jd frame/.style={draw=JDMuted,fill=white,rounded corners=1pt},
  jd tbdframe/.style={draw=jingdongred,dashed,fill=JDTint,rounded corners=1pt},
  jd chip/.style={draw=JDLine,fill=white,rounded corners=1.5pt,font=\sffamily\scriptsize,inner sep=2pt,align=center},
  jd redchip/.style={jd chip,draw=jingdongred,text=JDDark},
  jd cell/.style={jd chip,text width=#1},
  jd redcell/.style={jd redchip,text width=#1}
}

%% file: sections/00_abstract.tex
\begin{abstract}
A realistic robot video does not tell a learner which actions were commanded or whether task success was verified.
We build \textbf{Echo-RoboWorld}, a robotic data platform that adapts an action-conditioned video world model to head-camera views and projects synchronized end-effector targets into each view to guide both arms.
Each audited \emph{H-pack} pairs the complete generated clip with its original commanded actions and source provenance, without assigning a task success label.
On shared WorldArena scenes, Echo-RoboWorld achieves higher aesthetic quality (AQ) and lower FID and FVD than open baselines conditioned on text and an initial frame.
In ERWBench's motion-focused evaluation, it outperforms DreamDojo with an Overall score of $75.32$ versus $58.79$.
To probe action following, we hold or reverse the commanded trajectory and generate counterfactual futures from the same initial frame.
During continued world-action pretraining at a fixed update count, expanding Mixture-H from $10\text{k}$ to $982\text{k}$ distinct windows monotonically reduces held-out action loss from $0.02561$ to $0.00781$.
In a RoboTwin fine-tuning pilot, replacing $20\%$ of simulator head views raises clean Elo by $+52$ over simulator-only training, whereas larger quotas hurt clean performance despite gains under randomization.
Together, these results point to a single world model as a data platform for both pretraining and task fine-tuning.
\end{abstract}

%% file: figures/teaser.tex
\begin{figure}[H]
  \centering
  \includegraphics[width=\linewidth]{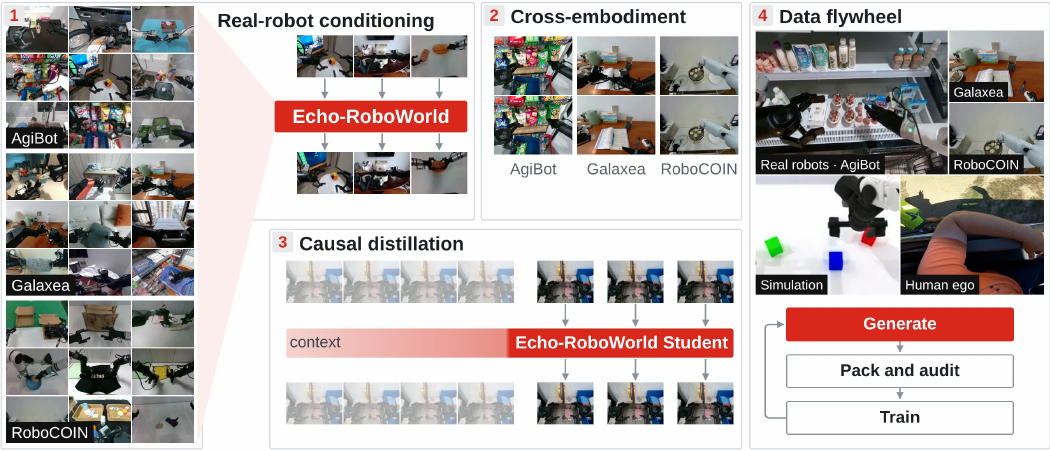}
  \caption{\textbf{Echo-RoboWorld turns generated futures into training data.}
  (1)~The initial view, EEF trajectory, and scene text condition generation.
  (2)~The same interface produces open-loop futures (H) across three real robot families.
  (3)~A distilled student continues generation from prior frames.
  (4)~Real and simulated robot episodes feed the generate to pack and audit to train loop.}
  \label{fig:teaser}
\end{figure}

%% file: sections/01_introduction.tex
\section{Introduction}
\label{sec:intro}

A robot demonstration records what the controller commanded and what the camera saw. An action-conditioned video world model can render another view of how the scene might evolve under those commands \citep{zhu2024irasim,guo2026ctrlworld,gao2026dreamdojo}. For a grasp, the recorded command tells us when the gripper should close. Whether it secured the object is a separate outcome that requires verification. Keeping track of that distinction matters when generated video becomes training data.

DreamGen and Grounded-Dreamer infer actions from synthesized videos to train policies \citep{jang2025dreamgen,jiang2026groundeddreamer}. DreamDojo uses an action-conditioned world model as a simulator for policy evaluation and planning \citep{gao2026dreamdojo}. BWM and GeniWorld also generate action-aligned trajectories for policy training \citep{bwm,geniworld}. We start from demonstrations whose actions are already known (\cref{tab:position}). Regenerating the head-camera observation lets us retain the original commands as supervision and study how the resulting pairs affect both world-action pretraining and task fine-tuning.

We build \textbf{Echo-RoboWorld} by adapting MiniMax H3 to robot head-camera footage \citep{minimax2026h3} (\cref{fig:teaser}). From the initial frame, the model generates a future conditioned on a scene description and the synchronized end-effector trajectories of both arms. We project the targets into the camera view so that the model receives the location and gripper opening for each hand at each timestep (\cref{fig:conditioning}). Each audited \emph{H-pack} pairs the complete generated clip with the original commands and identifies the source episode. Task success remains unlabeled.

On eight shared WorldArena scenes, Echo-RoboWorld achieves higher aesthetic quality and lower FID and FVD than the open baselines given text and an initial frame (\cref{tab:open-i2v}). On ERWBench, which emphasizes motion consistency and endpoint fidelity, it scores $75.32$ Overall compared with $58.79$ for DreamDojo (\cref{tab:erwbench}). To isolate the effect of a command on the generated motion, we keep the initial frame, scene description, and sampling noise fixed and generate futures with the recorded trajectory, a stationary command, or the trajectory played in reverse.

We then evaluate the generated observations in two training settings. In continued world-action pretraining, increasing Mixture-H from $10\text{k}$ to $982\text{k}$ distinct windows at a fixed update count lowers held-out action loss from $0.02561$ to $0.00781$, with improvements at every tested pool size (\cref{fig:scaling-report}). In a separate RoboTwin fine-tuning pilot, we replace the head view in a fraction of simulator training windows while retaining their wrist views and actions. A $20\%$ replacement rate improves clean Elo by $52$ points over simulator-only training. Higher rates lower clean Elo below that baseline, and the largest gain under randomization occurs at $60\%$ replacement (\cref{fig:robotwin-sft-bars}).

\begin{table*}[t]
  \centering
  \small
  \newcommand{\yes}{\textcolor{green!45!black}{\ding{51}}}
  \newcommand{\no}{\textcolor{red!47!gray}{\ding{55}}}
  \setlength{\tabcolsep}{3pt}
  \caption{\textbf{Downstream experiments with robot video models.}
  A check marks a reported experiment and a cross an unreported one.
  Policy evaluation includes closed-loop trials on hardware or in simulation. We evaluate fine-tuned policies in RoboTwin under clean and randomized conditions (\cref{fig:robotwin-sft-bars}).}
  \label{tab:position}
  \begin{tabular*}{\linewidth}{@{\extracolsep{\fill}}llccc@{}}
    \toprule
    & & \multicolumn{3}{c}{Reported downstream experiments} \\
    \cmidrule(l){3-5}
    Model & Control signal & Policy eval. & Policy training & WAM pretraining \\
    \midrule
    IRASim~\citeyearpar{zhu2024irasim} & Robot actions & \yes & \no & \no \\
    DreamGen~\citeyearpar{jang2025dreamgen} & Task text & \yes & \yes & \no \\
    DreamDojo~\citeyearpar{gao2026dreamdojo} & Robot actions & \yes & \no & \no \\
    Ctrl-World~\citeyearpar{guo2026ctrlworld} & Robot poses & \yes & \yes & \no \\
    Qwen-RobotWorld~\citeyearpar{qwenrobotworld} & Action descriptions & \no & \no & \no \\
    BWM~\citeyearpar{bwm} & Robot actions & \yes & \yes & \no \\
    GeniWorld~\citeyearpar{geniworld} & Rendered robot poses & \yes & \yes & \no \\
    Grounded-Dreamer~\citeyearpar{jiang2026groundeddreamer} & Task text & \yes & \yes & \no \\
    KineWorld~\citeyearpar{kineworld} & Transport fields & \no & \no & \no \\
    \midrule
    \rowcolor{jingdongred!8}
    \textbf{Echo-RoboWorld} & Projected EEF targets & \yes & \yes & \yes \\
    \bottomrule
  \end{tabular*}
\end{table*}

%% file: figures/gallery.tex
\begin{figure*}[t]
  \centering
  \includegraphics[width=\linewidth]{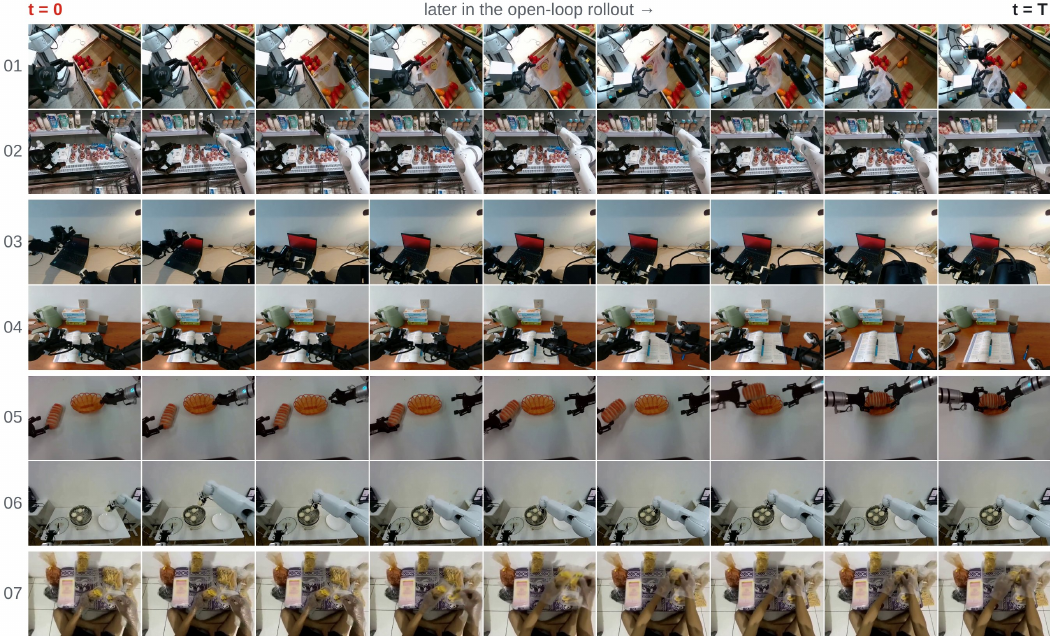}
  \caption{\textbf{Open-loop futures across robot families.}
  From top to bottom: two EEF-conditioned examples each for AgiBot, Galaxea, and RoboCOIN, followed by an out-of-domain human-ego example conditioned only on image and text (\cref{fig:ego-demo}). Each row starts at the initial view and samples the rollout at evenly spaced frame indices.}
  \label{fig:gallery}
\end{figure*}

%% file: sections/02_related.tex
\section{Related Work}
\label{sec:related}

\thinparagraph{Video priors and navigable worlds.}
General video generators provide priors for appearance and motion \citep{svd,wan2025,cogvideox,opensora2,ltxvideo}. Interactive models condition on learned action tokens or camera motion \citep{genie,lingbotworld,zhang2026echowm}, and Cosmos targets physical-world simulation \citep{cosmos,cosmospredict2,cosmos3}. We use the H3 keyframe interface \citep{minimax2026h3}, but control the grippers rather than the camera: both hands can move while the viewpoint stays fixed.

\thinparagraph{Action-conditioned world models.}
DreamDojo learns from human video with latent proxy actions before adapting to robot data \citep{gao2026dreamdojo}. IRASim and EnerVerse-AC condition on robot actions. Ctrl-World and GE-Sim use multiple views for policy evaluation \citep{zhu2024irasim,enerverseac,guo2026ctrlworld,gesim,gesim2}. Dianjing also adapts the H3 prior to action-conditioned simulation, and ProWorld adds proprioceptive feedback for closed-loop evaluation \citep{dianjing,proworld}. Qwen-RobotWorld uses natural language to specify actions across manipulation, driving, and navigation \citep{qwenrobotworld}. GeniWorld renders robot poses from a kinematic model, while KineWorld uses camera-aligned transport fields to concentrate training loss on moving regions \citep{geniworld,kineworld}. Echo-RoboWorld projects the commanded tool tips into each head-camera view and encodes the gripper opening at each target. We test whether changing the input action changes the video, separately from fidelity and task success \citep{actiondiagnosis,dreamtrue}.

\thinparagraph{Synthetic robot data and its evaluation.}
RoboTwin 2.0 and MimicGen expand the supply of demonstrations in simulation \citep{chen2025robotwin,mandlekar2023mimicgen}. DreamGen recovers pseudo-actions from synthesized videos, while Grounded-Dreamer keeps trajectories that succeed on replay \citep{jang2025dreamgen,jiang2026groundeddreamer}. BWM augments imitation learning with action-aligned rollouts and evaluates policies in closed loop \citep{bwm}. We study two choices in training with generated observations: how many distinct windows to use in world-action pretraining at fixed updates, and how often to substitute a generated head view during policy fine-tuning. Both experiments retain the recorded commands. WorldGym studies policy evaluation in a learned environment \citep{worldgym}. See \cref{sec:app-related} for a broader comparison.

%% file: sections/03_method.tex
\section{Echo-RoboWorld}
\label{sec:method}

Echo-RoboWorld adapts a video prior to the robot head camera, conditions it on bimanual motion, and audits its generated futures for training (\cref{fig:teaser}). Retaining the source actions lets downstream learners use their own action representations.

\subsection{Head-camera video adaptation}
\label{sec:adapt}

Manipulation requires a video prior that preserves the hands, objects, and camera geometry across frames.
Given an initial head-camera frame $v_0$, scene description $c$, and synchronized bimanual EEF trajectory $a_{1:T}$, Echo-RoboWorld models
\begin{equation}
  p_\theta(v_{1:T}\mid v_0,a_{1:T},c).
  \label{eq:task}
\end{equation}
Here $c$ anchors the embodiment, workspace, and target objects, while $a_{1:T}$ specifies bimanual hand pose and gripper timing over the rollout.

\thinparagraph{Video and action alignment.}
We align robot states to native video timestamps before slicing nonoverlapping windows. Each clip retains head-camera RGB, per-arm 3D position, 6D rotation, aperture in $[0,1]$ (closed to open), and joint angles where available. We retain the embodiment, coordinate frame, and gripper convention. Missing channels are masked, not interpreted as stationary motion.

\thinparagraph{Adaptation data.}
We tune on source robot and simulator videos at $480\times832$. We train the 294-frame (30\,fps) and 243-frame (24\,fps) recipes separately, without transferring checkpoints between them. The 243-frame action-conditioned model uses $176{,}553$ training windows from $68{,}245$ source episodes. See \cref{sec:app-method-details} for data counts.

\thinparagraph{Backbone preservation, objective, and tuning modes.}
We build on the pretrained MiniMax H3 (FL2VA / Ref2VA) backbone \citep{minimax2026h3}, keeping its 3D video VAE, VLM text encoder, and DiT architecture intact.
We precompute video latents, initial-frame conditioning, and text embeddings. We disable audio conditioning and loss.
We optimize under shifted rectified flow:
\begin{equation}
  z_\sigma = (1-\sigma)z_0 + \sigma\epsilon, \qquad \sigma = \frac{12u}{1+11u}, \quad u\sim\mathcal{U}(0,1),
  \label{eq:rf}
\end{equation}
at model time $t{=}1{-}\sigma$, with target $\epsilon{-}z_0$ after converting the backbone's velocity convention. The shift emphasizes high-noise timesteps. Image-to-video tuning updates DiT LoRA adapters without action inputs. Echo-RoboWorld additionally conditions the model on calibrated EEF maps and scene captions.

\subsection{Decoupled EEF conditioning and scene text}
\label{sec:eef}
\input{figures/conditioning}

Under a fixed head camera, viewpoint controls do not specify hand motion and scene text leaves contact timing ambiguous (\cref{fig:conditioning}).
We therefore decouple numerical EEF control from static scene descriptions and reinforce spatial action responsiveness without distorting the video prior.

\thinparagraph{Relative trajectories, masks, and calibrated spatial maps.}
On the trajectory branch, we express each valid arm's pose relative to frame~0 in its source coordinate frame:
\begin{equation}
  \Delta p_t = p_t - p_0, \qquad \Delta R_t = R_0^\top R_t,
  \label{eq:relpose}
\end{equation}
and normalize pose changes within each embodiment and coordinate convention. Aperture stays in $[0,1]$. When neither arm has valid position and rotation, the action branch contributes zero and generation falls back to image and text.
To localize the hands, we project valid tool tips with verified calibration and retain only projections inside the image with depth $z>0.05$\,m. Each arm contributes three channels on the latent patch grid: a Gaussian heatmap ($\sigma{=}1.5$ cells), normalized depth weighted by that heatmap, and aperture weighted by the same heatmap.

\thinparagraph{Spatial residual conditioning.}
Frame-level modulation broadcasts an action across all image patches and cannot specify where it occurs. Instead, we inject the six-channel map $m_t$ into the video patch tokens as a residual from the initial pose:
\begin{equation}
  \tilde{m}_t = m_t - m_0, \qquad \Delta h_t = g \cdot \alpha \cdot W_{\mathrm{in}}\bigl(\mathrm{Norm}(\tilde{m}_t)\bigr),
  \label{eq:eefspatial}
\end{equation}
where $\mathrm{Norm}$ applies running per-channel standardization, $W_{\mathrm{in}}$ is zero-initialized, $\alpha$ is a learnable gate, and $g$ is a residual gain.
Subtracting $m_0$ isolates changes in hand location and aperture. The zero-initialized projection preserves the pretrained behavior at initialization. We upweight the velocity loss around the end effectors, use action dropout and guidance supervision for single-pass sampling, and restrict LoRA updates to early DiT blocks (\cref{sec:app-method-details}). For checkpoint selection, we compare true, stationary, reversed, and absent trajectories under matched seeds and inspect image sharpness (\cref{sec:app-card}).

\thinparagraph{Scene text.}
PE-v3 captions describe the robot, workspace, and target objects from the initial frame alone. They omit arm motion and gripper timing so that the EEF trajectory specifies motion. We exclude candidates without a matching caption.

\subsection{Efficient batch generation}
\label{sec:platform}

We reduce rollout cost in three places. Video sparse attention (VSA) reduces attention work in the student; few-step distillation compresses the teacher ODE into a short student sampler with guidance-fit targets; and an optional approximate decoder reduces export cost while the full video VAE still encodes the first frame. We keep the teacher's spatial EEF residual path during distillation and re-check action response with matched interventions before promoting a student for batch generation. Parallel generation increases batch throughput rather than single-window speed.

\subsection{Audited H-packs and training consumers}
\label{sec:hpack}
\input{figures/workflow}
\input{figures/data_mix}

An \emph{H-pack} stores the generated head-camera video, initial frame, source actions, available spatial maps, and the link to the source episode (\cref{fig:workflow}). The actions specify intended motion, not what the generated gripper actually executed.

\thinparagraph{Audit and supervision.}
We distinguish real teleoperation (\textbf{R}), simulator demonstrations or independently verified executions (\textbf{S}), and generated video with source actions (\textbf{H}). The audit checks completeness and provenance (\textbf{G0}) and valid trajectories and video--action alignment (\textbf{G1}). We exclude failed checks, including undecodable videos. Verified execution, success, or preference evidence (\textbf{G2}) is separate. H-packs always leave task success unknown.

\subsubsection{Training datasets}
\label{sec:consumers}

\Cref{fig:data-mix} distinguishes candidate videos before generation from audited windows for training.

\thinparagraph{Mixture-H for world-action training.}
Mixture-H contains $982{,}430$ training windows and $4{,}096$ holdout windows from disjoint source episodes. To continue OpenWAM~$\alpha$ training, we pair nine generated frames and scene text with absolute EEF targets from the source. Video and action flow-matching losses receive equal weight, and we mask unsupported action dimensions (\cref{sec:app-loss,sec:app-method-details}).

\thinparagraph{RoboTwin pairs for task fine-tuning.}
Separately, $88{,}939$ RoboTwin windows pass the audit, and $16{,}889$ pair uniquely with simulator training episodes. A downstream learner can substitute the generated head-camera view while keeping the original wrist views, controller targets, and simulator-only normalization. Pairing does not verify the generated outcome.
\FloatBarrier

%% file: figures/conditioning.tex
\begin{figure}[t]
  \centering
  \includegraphics[width=\linewidth]{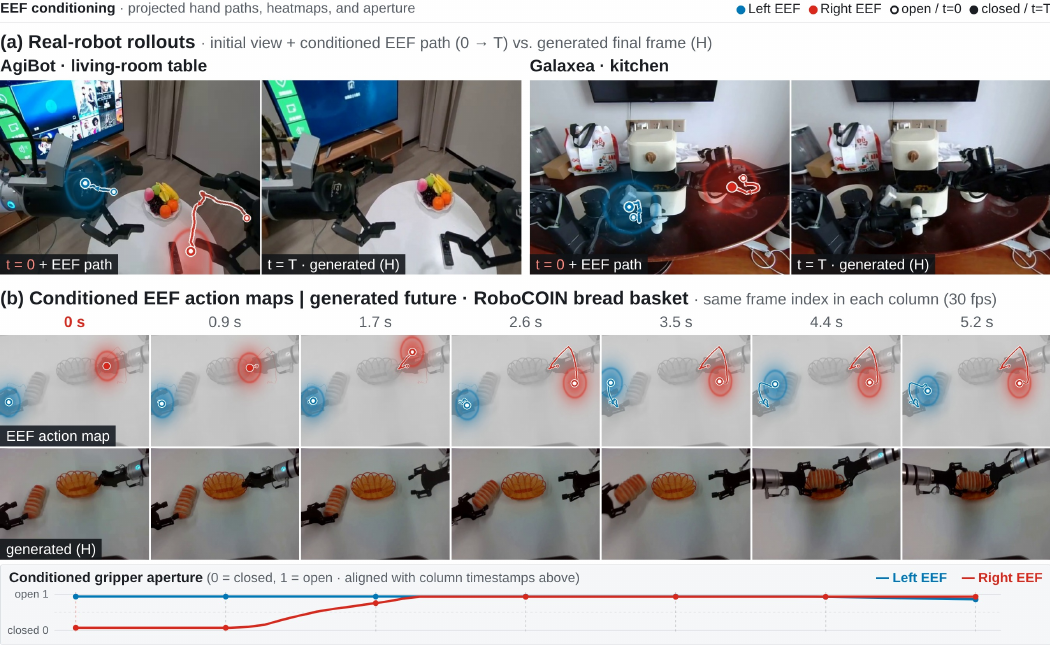}
  \caption{\textbf{EEF conditioning specifies hand motion at a fixed viewpoint.}
  (a)~Projected trajectories and terminal targets on each initial view (left arm: blue; right arm: red), paired with the final generated frame.
  (b)~EEF maps, generated frames, and input aperture profiles on a common timeline for the RoboCOIN bread-basket example. The maps show the commanded motion, not measured gripper motion.}
  \label{fig:conditioning}
\end{figure}

%% file: figures/workflow.tex
\begin{figure}[t]
  \centering
  \includegraphics[width=0.75\linewidth]{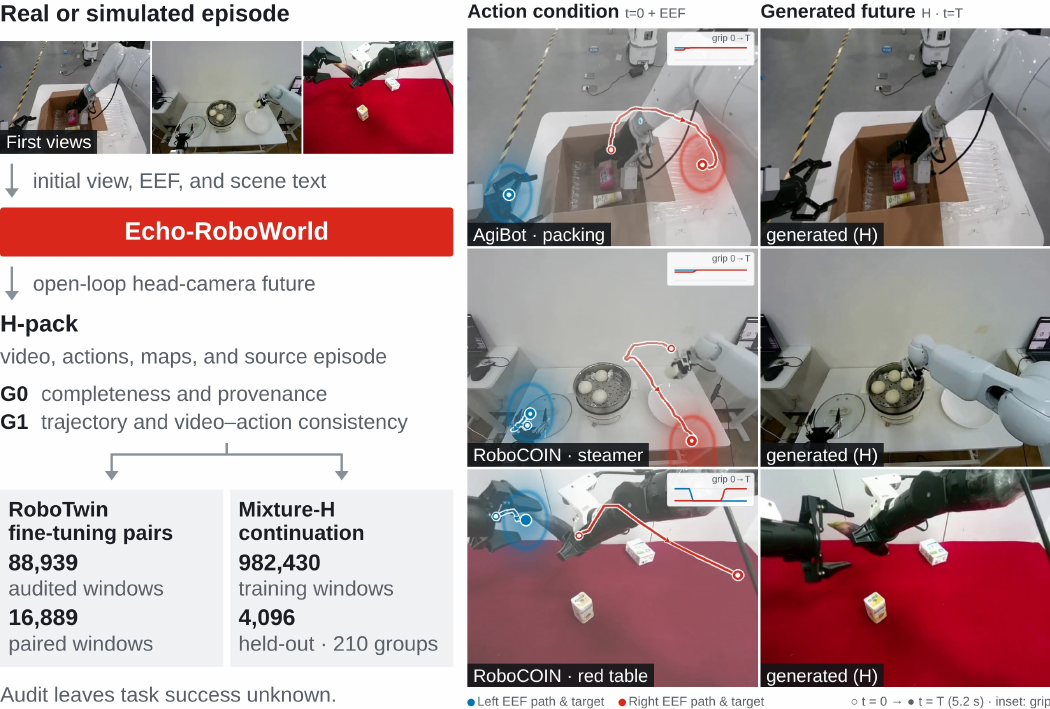}
  \caption{\textbf{Auditing and using generated futures.}
  Left: each H-pack retains the generated observation, source actions, and episode provenance. G0 and G1 screen inputs for Mixture-H continuation or, separately, for pairing with RoboTwin demonstrations. Neither audit verifies task success (G2).
  Right: projected EEF paths, terminal targets, and aperture profiles on the initial view, paired with the generated frame at $5.2$\,s.}
  \label{fig:workflow}
\end{figure}

%% file: figures/data_mix.tex
\begin{figure}[t]
  \centering
  \includegraphics[width=\linewidth]{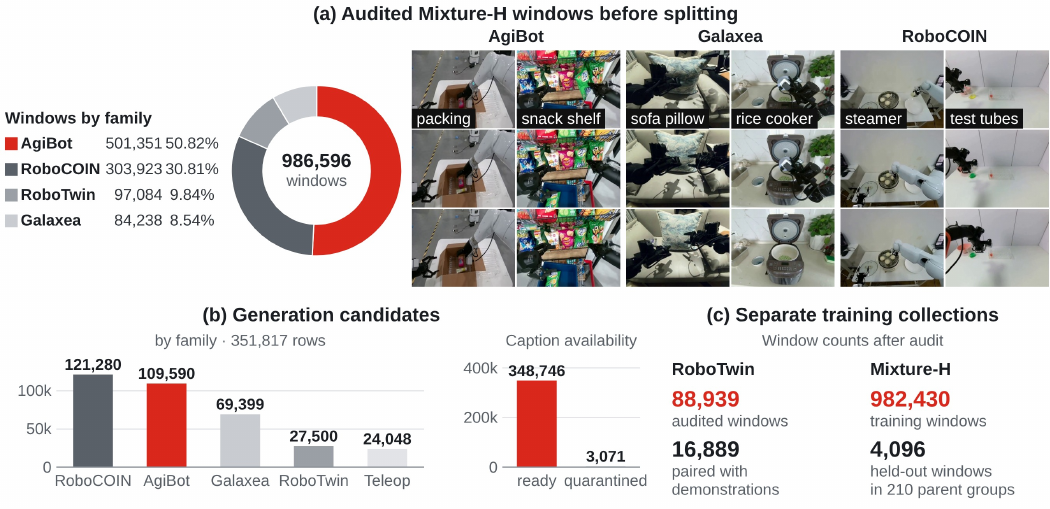}
  \caption{\textbf{From generation candidates to audited training data.}
  (a)~Mixture-H family composition before the split and selected generated examples.
  (b)~Source candidates by family and caption availability before windowing.
  (c)~The Mixture-H split and the separately audited RoboTwin collection. Input rows and audited windows are different units (\cref{sec:app-method-details}).}
  \label{fig:data-mix}
\end{figure}

%% file: sections/04_experiments.tex
\section{Experiments}
\label{sec:experiments}

\subsection{Evaluation setup}
\label{sec:eval-setup}
\noindent\textbf{WorldArena.} We compare models on eight Track~1 scenes using image quality (IQ), aesthetic quality (AQ), dynamics (Dyn), and agreement with the observed future \citep{shang2026worldarena}. Open image-to-video (I2V) models receive the initial frame and text; Echo-RoboWorld also receives EEF conditioning.

\noindent\textbf{EWMBench and WorldOracle.} We report published scores for context alongside our local estimates \citep{yue2025ewmbench,duan2026worldoracle}. Echo-RoboWorld's EWMBench result uses a local adaptation. Its WorldOracle result measures Interaction only, not the published Overall. Neither is an official submission.

\noindent\textbf{ERWBench (Echo Robotic World Bench).}
\label{sec:erwbench}
Inspired by the diversity of embodied video on the internet, we select 50 clips spanning tasks, scenes, and interactions. Each example pairs an initial RGB frame and action condition with time-aligned future observations used as references. Visual RSI scores canonical fidelity, temporal quality, detail sharpness, and endpoint quality on a matched $5$\,s horizon ($1$--$4$\,s pairs plus a $5$\,s endpoint). The embodied Overall ranks motion consistency and endpoint fidelity ($0.30/0.50/0.20$ on fidelity, temporal, endpoint); detail sharpness is reported but excluded from Overall so open-I2V texture gains cannot dominate. Predictions are upsampled to a fixed reference resolution before scoring. Panel~(c) reports the rsi5 board with both action-conditioned models and open I2V references. See \cref{sec:app-local-vs-official,sec:app-erwbench} for protocol details.

\subsection{Video quality}
\label{sec:exp-local}
On the shared WorldArena scenes, Echo-RoboWorld leads on AQ and JEPA and has the lowest FID and FVD. It does not lead on image quality or dynamics (\cref{tab:open-i2v}). On ERWBench, Echo-RoboWorld scores $75.32$ Overall, ahead of Cosmos~3~Nano ($71.55$) and DreamDojo ($58.79$) under the same matched $5$\,s rsi5 protocol (\cref{tab:embodied-situate}, panel~c). \Cref{fig:paired-future} shows the complementary paired-future scores.

\begin{table}[!htbp]
  \centering
  \footnotesize
  \setlength{\tabcolsep}{4.5pt}
  \caption{\textbf{WorldArena Track~1 on eight shared scenes.} Paired futures span $0.1$--$2.4$\,s. Bold marks the best value in each column.}
  \label{tab:open-i2v}
  \label{tab:open-i2v-paired}
  \begin{tabular}{@{}lrrrrrrr@{}}
    \toprule
    & \multicolumn{4}{c}{\textbf{Video quality}} & \multicolumn{3}{c}{\textbf{Paired futures}} \\
    \cmidrule(lr){2-5} \cmidrule(lr){6-8}
    \textbf{Model} & IQ$\uparrow$ & AQ$\uparrow$ & JEPA$\uparrow$ & Dyn$\uparrow$ & LPIPS$\downarrow$ & FID$\downarrow$ & FVD$\downarrow$ \\
    \midrule
    Wan2.2-TI2V-5B & 0.4248 & 0.3272 & 0.2002 & 0.4919 & \textbf{0.3130} & 199.9 & 1443 \\
    CogVideoX-5b-I2V & \textbf{0.5545} & 0.4036 & 0.2147 & 0.4183 & 0.4182 & 228.1 & 1995 \\
    Open-Sora-v2 & 0.4650 & 0.3693 & 0.1391 & 0.3910 & 0.3987 & 263.2 & 1708 \\
    LTX-Video & 0.2955 & 0.3169 & 0.1586 & \textbf{0.5124} & 0.3519 & 228.9 & 1858 \\
    LingBot-30B-A3B & 0.3273 & 0.2274 & 0.0021 & 0.1244 & 0.4505 & 472.2 & 1894 \\
    \midrule
    \rowcolor{jingdongred!8}
    \textbf{Echo-RoboWorld} & 0.5511 & \textbf{0.4342} & \textbf{0.3204} & 0.5055 & 0.3806 & \textbf{197.1} & \textbf{1397} \\
    \bottomrule
  \end{tabular}
\end{table}

\begin{table*}[!htbp]
  \centering
  \footnotesize
  \setlength{\tabcolsep}{4.5pt}
  \caption{\textbf{Published context and local ERWBench results.}
  (a, b)~Published references \citep{yue2025ewmbench,duan2026worldoracle} and local Echo-RoboWorld scores (WorldOracle: Interaction only).
  (c)~Local Visual RSI Overall under matched $5$\,s rsi5 (motion-first Overall; sharpness reported but not aggregated).
  Cosmos~3~Nano and LingBot-Video are open I2V references without EEF; the remaining rows are action-conditioned.
  Bold marks the best result within each comparable group.}
  \label{tab:embodied-situate}
  \label{tab:ewm-reference}
  \label{tab:wo-reference}
  \label{tab:erwbench}
  \begin{tabular}{*{3}{l>{\raggedleft\arraybackslash}p{0.115\linewidth}}}
    \toprule
    \multicolumn{2}{c}{\textbf{(a) EWMBench}} &
    \multicolumn{2}{c}{\textbf{(b) WorldOracle}} &
    \multicolumn{2}{c}{\textbf{(c) ERWBench}} \\
    \cmidrule(lr){1-2} \cmidrule(lr){3-4} \cmidrule(lr){5-6}
    Model & Score$\uparrow$ & Model & Score$\uparrow$ & Model & Overall$\uparrow$ \\
    \midrule
    EnerVerse\_FT & 4.7010 & GE-Sim 2.0 & 72.25 & Cosmos~3~Nano & 71.55 \\
    LTX\_FT       & 4.5493          & Cosmos 3   & 54.83          & DreamDojo     & 58.79 \\
    Kling        & 3.8698          & DreamDojo  & 53.32          & LingBot-Video & 57.62 \\
    COSMOS-7B    & 3.2872          & Ctrl-World & 46.85          & Ctrl-World    & 57.17 \\
    LTX          & 2.9676          & IRASim     & 44.36          & IRASim        & 44.85 \\
    \midrule
    \rowcolor{jingdongred!8}
    \textbf{Echo-RoboWorld} & \textbf{4.8881} & \textbf{Echo-RoboWorld} & \textbf{85.10} & \textbf{Echo-RoboWorld} & \textbf{75.32} \\
    \bottomrule
  \end{tabular}
\end{table*}

\subsection{Adaptation fidelity}
\label{sec:exp-fidelity}
Echo-RoboWorld reconstructs future observations more faithfully than the untuned FL2VA backbone on 12 matched AgiBot examples. PSNR rises by $1.36$\,dB and SSIM by $0.1088$, while LPIPS falls by $0.0647$ (\cref{fig:fidelity}). This comparison measures the combined effect of head-camera tuning and spatial EEF conditioning (\cref{sec:app-matched-fidelity}).
\input{figures/fidelity_bars}

\subsection{Fixed-budget Mixture-H continuation}
\label{sec:exp-pretrain}
More distinct Mixture-H windows lower held-out action loss at fixed updates. Holding the update budget fixed isolates observation diversity from optimization length: smaller pools revisit the same windows across more epochs rather than receiving fewer gradient steps. Starting from OpenWAM~$\alpha$ (seed~42), we continue training on nested subsets with $N\in\{10\text{k},30\text{k},100\text{k},300\text{k},982\text{k}\}$ distinct audited windows and allot $C{=}32{,}768$ updates to each. All runs use the same $4{,}096$-window holdout, whose parent episodes are strictly disjoint from training (\cref{sec:app-loss}).

At the budget endpoint, parent-isolated held-out action flow-matching loss $L_{\mathrm{action,valid}}$ falls monotonically from $0.02561$ to $0.00781$. With smaller subsets, held-out loss turns upward while training loss continues to fall, confirming that repeated exposure drives overfitting when unique coverage is scarce (\cref{fig:scaling-report}).
\input{figures/scaling_report}

Each of the four source families improves at the endpoint as the pool grows (\cref{fig:family-bars,tab:continuation}), so the pooled gain reflects lower error within every family rather than a shift in aggregate composition. Whereas DreamDojo deploys an action-conditioned world model as an interactive simulator for in-WM policy applications \citep{gao2026dreamdojo}, this protocol evaluates audited H-packs as a pretraining observation pool. The monotonic drop shows that added H diversity improves cross-parent action prediction in the H domain, yet it remains an H-domain action proxy and does not establish native closed-loop policy success.
\input{figures/family_bars}
\FloatBarrier

The scratch sweep asks how to spend compute when data size is fixed. On the $N{=}300\text{k}$ subset, the smallest tested model achieves the lowest held-out action and video losses at matched proxy FLOPs (\cref{fig:scratch-bars}). Within this grid, spending the budget on more updates works better than spending it on more parameters.
\input{figures/scratch_bars}

\Cref{fig:validation} shows how the training pairs are formed. In the AgiBot example, the recorded end-effector trajectory conditions the generated future and supplies its action targets. The RoboTwin bottle-picking example pairs two head views of the same commanded motion, one from the simulator and one generated. This pairing lets us vary the visual input during policy fine-tuning while keeping the action targets fixed.
\input{figures/validation}

\subsection{RoboTwin head substitution SFT}
\label{sec:exp-downstream}
In a closed-loop RoboTwin pilot, head substitution exhibits a dose-dependent tradeoff between clean execution and randomized robustness (\cref{fig:robotwin-sft-bars}). We fine-tune OpenWAM~$\alpha$ with three views on $32\text{k}$ windows for $2\text{k}$ updates (seed~42). At quotas of $0\%$, $20\%$, $40\%$, $60\%$, and $80\%$, we replace only head RGB with paired audited H, retaining the S wrist views, parent EEF targets, and S-only normalization.

Relative to the $0\%$ simulator-only arm, a modest $20\%$ H quota raises clean Elo by $+52$, whereas $40\%$, $60\%$, and $80\%$ push clean Elo below baseline (to $-26$, $-101$, and $-128$). Randomized Elo rises through $60\%$ H ($+223$) and then eases slightly at $80\%$ ($+195$), so further substitution past mid dose continues to hurt clean execution without additional randomized gain. On clean evaluation, Elo gains concentrate in a few tasks such as dual-bottle and dual-shoe pick-and-place, while several others show no gain past $20\%$ H. This split reflects what audited H contributes in SFT: synthetic head views supply visual variety that can broaden randomized robustness and aid clean generalization at low dose, but displacing too many trusted simulator demonstrations erodes clean execution. These are downstream pilot policy outcomes under mixed training, not evidence of native task success in the generated H windows.
\input{figures/robotwin_sft_bars}

%% file: figures/fidelity_bars.tex
\begin{figure}[!htb]
  \centering
  \includegraphics[width=0.92\linewidth]{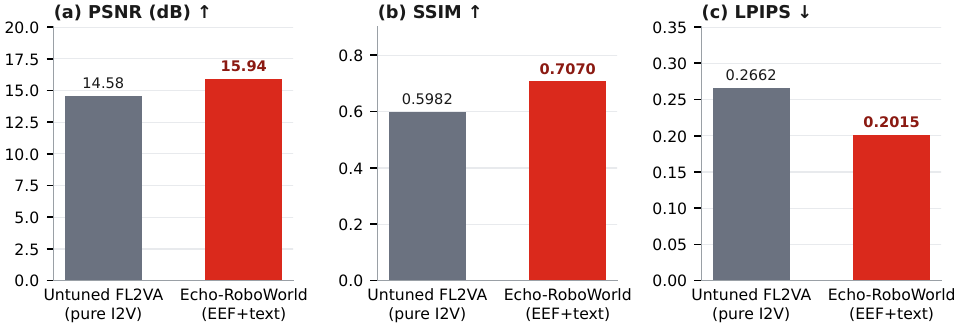}
  \caption{\textbf{Echo-RoboWorld improves matched head-camera fidelity.}
  Comparison with untuned FL2VA over 242 future frames per clip on 12 AgiBot episodes. The episodes overlap Echo-RoboWorld's training data (\cref{sec:app-matched-fidelity}).}
  \label{fig:fidelity}
\end{figure}

%% file: figures/scaling_report.tex
\begin{figure}[H]
  \centering
  \includegraphics[width=\linewidth]{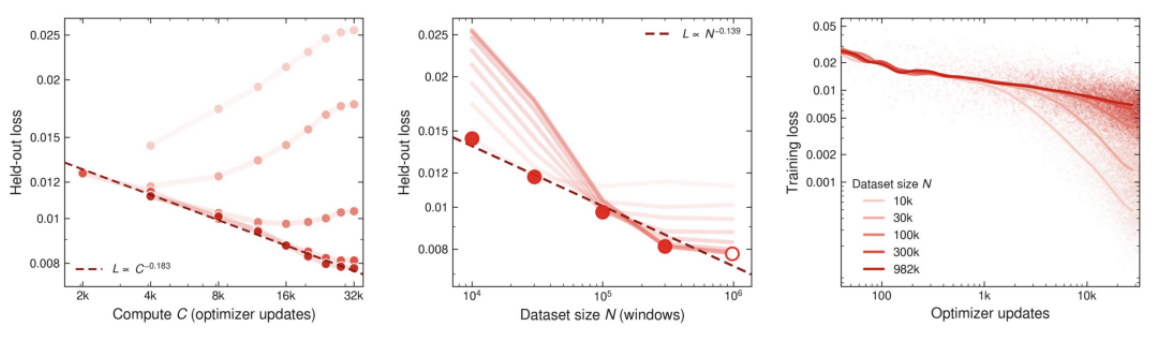}
  \caption{\textbf{Data size and optimizer updates shape continuation loss.}
  Left: the lower envelope of held-out action loss scales as $C^{-0.183}$ over the measured update range.
  Center: the best loss observed at each pool size from $10\mathrm{k}$ to $300\mathrm{k}$ scales as $N^{-0.139}$. The open $982\mathrm{k}$ point reached the update limit and is excluded from the fit.
  Right: on small pools, training loss continues to fall after held-out loss rises. Both fits summarize a single seed.}
  \label{fig:scaling-report}
\end{figure}

%% file: figures/family_bars.tex
\begin{figure}[!htb]
  \centering
  \includegraphics[width=\linewidth]{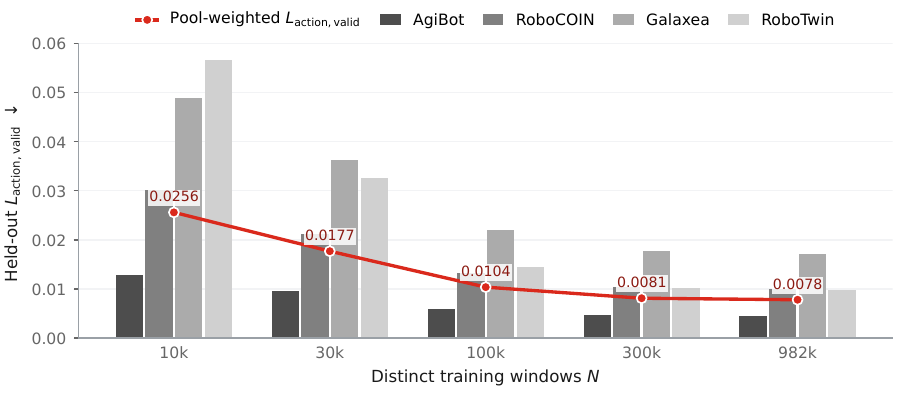}
  \caption{\textbf{Action loss falls in every source family at fixed updates.}
  Setting: the same OpenWAM~$\alpha$ continuation budget as \cref{fig:scaling-report}
  ($C{=}32{,}768$ updates, seed~42) on nested Mixture-H pools
  $N\in\{10\text{k},30\text{k},100\text{k},300\text{k},982\text{k}\}$, evaluated on the shared $4{,}096$-window parent-disjoint holdout.
  Grouped bars report family-wise held-out $L_{\mathrm{action,valid}}$ for AgiBot, RoboCOIN, Galaxea, and RoboTwin; the red markers are the pool-weighted mean used in the main scaling headline (\cref{tab:continuation}).
  Every family improves as distinct audited windows increase, so the pooled drop from $0.02561$ to $0.00781$ is not driven by a single source dominating the mix.}
  \label{fig:family-bars}
\end{figure}

%% file: figures/scratch_bars.tex
\begin{figure}[htbp]
  \centering
  \includegraphics[width=0.83\linewidth]{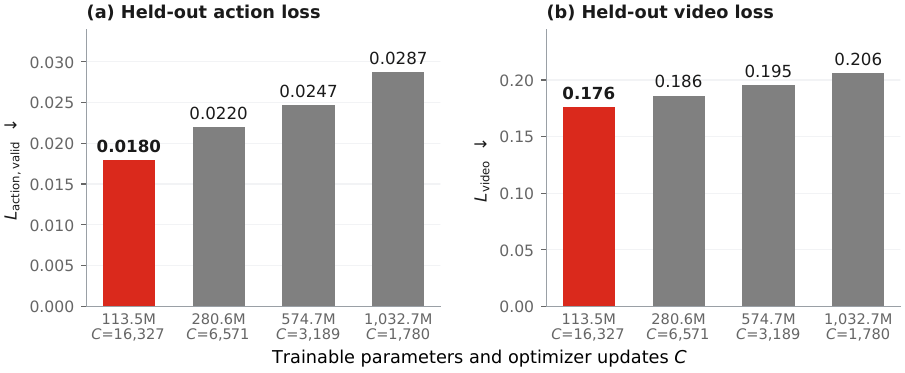}
  \caption{\textbf{The smallest tested model leads at matched proxy FLOPs.}
  (a)~Held-out action loss. (b)~Held-out video loss. The $113.5$M model lies at the edge of the tested capacity grid (\cref{tab:scratch}).}
  \label{fig:scratch-bars}
\end{figure}

%% file: figures/validation.tex
\begin{figure}[!htb]
  \centering
  \includegraphics[width=\linewidth]{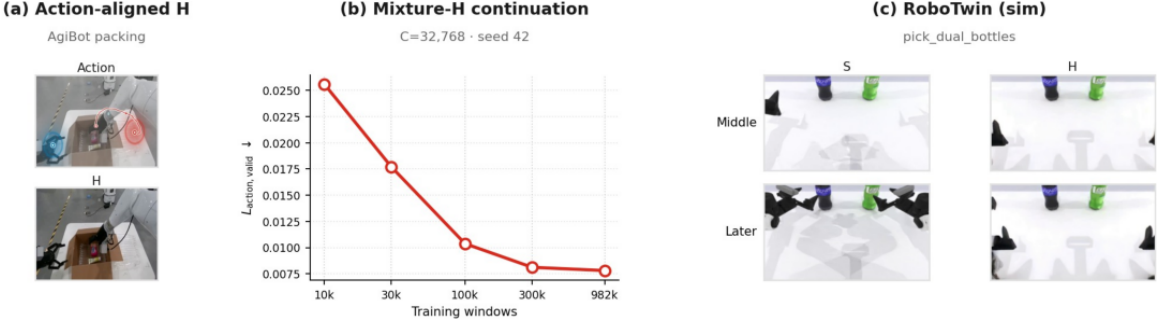}
  \caption{\textbf{Generated training pairs and held-out action loss.}
  (a)~An AgiBot EEF condition and its generated future (H).
  (b)~Mixture-H action loss after $32{,}768$ updates falls as the number of distinct training windows grows.
  (c)~Source simulator frames (S) and paired generated observations (H) for a RoboTwin bottle-picking example.}
  \label{fig:validation}
\end{figure}

%% file: figures/robotwin_sft_bars.tex
\begin{figure}[htbp]
  \centering
  \includegraphics[width=\linewidth]{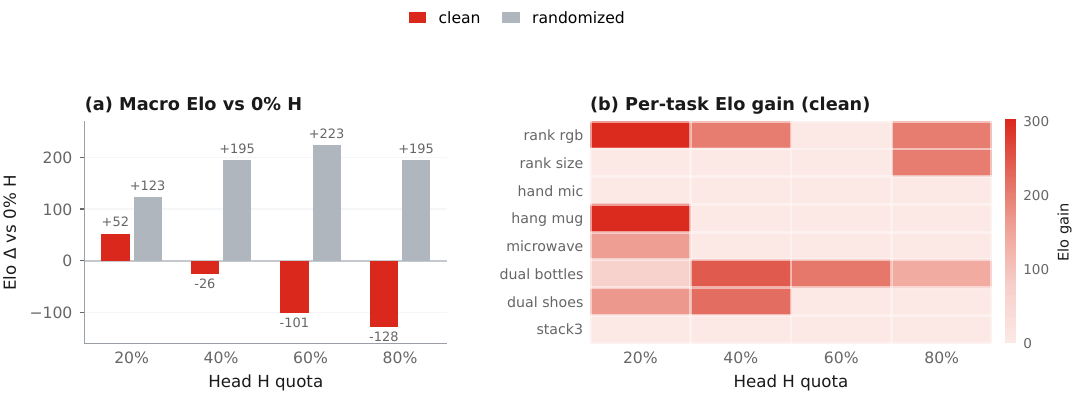}
  \caption{\textbf{Clean and randomized success respond differently to head substitution.}
  (a)~Macro Elo $\Delta$ versus the $0\%$ H arm for $20$--$80\%$ H (no $0\%$ bars).
  (b)~Per-task Elo \emph{gain} on \texttt{demo\_clean} (pale pink$\rightarrow$red; non-positive cells stay blush).
  Three-view SFT substitutes audited H for head RGB only.}
  \label{fig:robotwin-sft-bars}
\end{figure}

%% file: sections/05_limitations.tex
\section{Limitations}
\label{sec:limitations}

One head-camera view can hide a gripper or contact surface, and whole-frame similarity can reward a static background. Calibration and absolute EEF availability also vary across robots. Synchronized views and relative action spaces are natural extensions. Faster generation may sacrifice fine-grained action response (\cref{sec:app-d243}).

The Mixture-H continuation and scratch sweeps use a single seed and evaluate held-out generated observations. Lower action loss does not establish policy transfer or task success. The closed-loop RoboTwin SFT pilot also uses a single seed and a subset of tasks; full-suite and multi-seed evaluation remain open. ERWBench and the matched AgiBot study are small local diagnostics rather than independent generalization tests. Redistribution of real robot footage remains subject to the source datasets' licenses.

%% file: sections/06_conclusion.tex
\section{Conclusion}
\label{sec:conclusion}

Echo-RoboWorld turns a recorded action sequence into a second head-camera observation that a learner can pair with the same commands. Projecting the end-effector targets into the image gives the generator a spatial reference for each arm, and retaining the source episode makes each training pair traceable. The two downstream experiments identify different ways to use these observations. At a fixed pretraining budget, a larger pool of distinct windows reduced action prediction loss on unseen source episodes across all four data families. In the RoboTwin pilot, replacing one in five simulator head views gave the highest clean Elo among the tested mixtures. Under randomization, the largest gain came from replacing three in five. The choice of mixture in fine-tuning therefore depends on the conditions in which the policy will run.

%% file: sections/appendix_protocols.tex
\section{Evaluation protocols and training data}
\label{sec:appendix}

\subsection{Adaptations of public benchmarks}
\label{sec:app-local-vs-official}
\Cref{tab:open-i2v,tab:embodied-situate} report local comparisons, not official submissions. Published reference scores retain their original definitions.

\thinparagraph{WorldArena.}
The open I2V models receive the $320\times240$ first frame and original text. Echo-RoboWorld receives the same scene with calibrated EEF maps and templated instructions at $480\times832$. The template preserves the original instruction without a vision-language rewrite. The differing inputs preclude an I2V ranking. We score IQ and Dyn on 49 frames at $320\times240$ and 10\,fps and omit the official EWMScore and Track~2 \citep{shang2026worldarena,worldarena2}. The 16-scene subset in \cref{fig:paired-future} contains all eight shared scenes and is not independent.

\thinparagraph{EWMBench.}
The local adaptation uses 12 robot clips and computes sparse DINO SceneC at 1\,Hz, with paired CLIP distance as a separate diagnostic. It does not reproduce the official dataset or scoring protocol \citep{yue2025ewmbench}. \Cref{sec:app-ewm-control} reports a separate scorer check.

\thinparagraph{WorldOracle.}
We evaluate KeyArea and Interaction on 20 EEF-conditioned head-camera clips and report Interaction in \cref{tab:wo-reference}. We do not evaluate multiple views, Physical Judge, or the official Overall \citep{duan2026worldoracle}.

\thinparagraph{Dense paired futures.}
For \cref{tab:open-i2v,fig:paired-future}, we sample $0.1$--$2.4$\,s at 10\,fps and letterbox to $320\times240$. LPIPS uses Squeeze features. FID uses six frames per case; FVD uses one 24-frame clip per case. These distributional scores describe the selected cases rather than population estimates.

\subsection{ERWBench protocol}
\label{sec:app-erwbench}
Inspired by the variety of internet embodied video, ERWBench selects 50 robot clips to span tasks, scenes, and interactions. Each example contains an initial RGB frame, source actions, and time-aligned future RGB used only as a scoring reference. Action-conditioned models receive the same initial view and EEF conditioning in their supported representations; Echo-RoboWorld also uses a scene description. Alongside these models, we evaluate open I2V references (LingBot-Video and Cosmos~3~Nano) with the same first frame and scene caption but no EEF input. ERWBench is a local diagnostic on training-overlapping examples, not a held-out benchmark.

We bicubically upsample generated frames to the fixed $640\times480$ reference resolution before scoring. Under Visual RSI rsi5, every model---action-conditioned or open I2V---is scored on a matched horizon of $1$--$4$\,s paired futures and a $5$\,s endpoint, without padding. The $0$--$100$ Overall uses motion-first weights $(0.30,0.50,0.20)$ on fidelity, temporal quality, and endpoint quality; detail sharpness is still reported as a diagnostic axis but is excluded from Overall so open-I2V texture gains cannot dominate the ranking. Temporal quality itself emphasizes optical-flow warp consistency. \Cref{tab:erwbench} reports this mixed board (Echo $75.32$, Cosmos~3~Nano $71.55$, DreamDojo $58.79$, LingBot-Video $57.62$, Ctrl-World $57.17$, IRASim $44.85$).

\subsection{Matched head-camera fidelity}
\label{sec:app-matched-fidelity}
Both models use the same first frame, scene caption, and seed for each 243-frame window at 24\,fps. They generate at $480\times832$ with 40 denoising steps, guidance scale~1, and the full video VAE decoder. Echo-RoboWorld adds spatial EEF residuals; the reference is untuned FL2VA. We exclude frame~0 and average scores across the 242 future frames and then across source episodes. All 12 episodes overlap Echo-RoboWorld's training data. The comparison does not isolate EEF conditioning or measure generalization to new episodes.

\subsection{Matched action interventions}
\label{sec:app-card}
We hold the source window, initial frame, scene description, sampler, and noise fixed when comparing true, stationary, time-reversed, and absent trajectories. We also use a language-only motion control in checkpoint checks. Reversal tests the generator's response, not whether the reversed motion is executable. The true-versus-stationary future-frame PSNR contrast measures local action response separately from appearance or success. Verified calibration comes from official extrinsics or a perspective-$n$-point fit; we exclude missing calibration or out-of-view tool tips as appropriate.

\subsection{Held-out action loss}
\label{sec:app-loss}
We use four fixed timestep and noise draws per held-out window. The joint video--action model receives a clean initial frame and source proprioception. For window $s$, let $a_{skj}$ be the action target at step $k$ and dimension $j$, and let $\hat u_{sdkj}$ be the predicted action velocity for draw $d$. Define $J_{sk}$ as the valid dimensions, $K_s=\{k:\lvert J_{sk}\rvert>0\}$, and $w_{sd}$ as the action scheduler's timestep weight. The per-window loss is
\begin{equation}
  \ell_s = \frac{1}{4}\sum_{d=1}^{4}\frac{w_{sd}}{|K_s|}
    \sum_{k\in K_s}\frac{1}{|J_{sk}|}\sum_{j\in J_{sk}}
    \bigl(\hat u_{sdkj}-(\epsilon_{sdkj}-a_{skj})\bigr)^2.
\end{equation}
We average within each family and combine family means using fixed training-pool proportions: $L_{\mathrm{action,valid}}=\sum_f p_f\operatorname{mean}_{s\in f}\ell_s$. We exclude windows with no valid action or proprioception rather than assigning them zero loss. Optimizer updates index the budget for the fixed continuation recipe; they are not measured FLOPs.

\subsection{Adaptation and data preparation}
\label{sec:app-method-details}
\thinparagraph{Head-camera adaptation (\cref{sec:adapt}).}
The 294-frame recipe has $175{,}304$ encoded source windows. For the 243-frame recipe, the action-conditioned training set contains $176{,}553$ windows from $68{,}245$ source episodes, selected from $276{,}268$ encoded windows. The earlier 243-frame image-only tuning count and the H3 foundation pretraining total are not available. We retain native source-frame indices when resampling. Image-only tuning uses rank-16 LoRA on attention and feed-forward projections without action inputs.

\thinparagraph{Action conditioning (\cref{sec:eef}).}
Frame-Ada conditions a frozen DiT with relative trajectories and embodiment embeddings through zero-initialized adaptive normalization heads scaled by $0.02$. Its modulation is uniform within a frame. For spatial residuals, the initial gate is $\alpha_0{=}0.1$ and the residual gain is $g{=}12.0$. The EEF-region loss weight is $8.0$, action dropout is $0.2$, and the guidance supervision scale is $3.0$. We use rank-16 LoRA in the first 16 DiT blocks, with learning rates of $5\times10^{-6}$ for the backbone adapters and $2\times10^{-4}$ for the action branch. In early comparisons, more aggressive updates sometimes distorted arms or inverted tracking.

\thinparagraph{Mixture-H generation and split (\cref{sec:consumers}).}
Of $351{,}817$ candidate rows, $348{,}746$ have matching captions; we set the rest aside. We attempt $1{,}754{,}202$ windows, generate $992{,}956$, and accept $986{,}596$ after audit. Splitting by source episode yields $982{,}430$ training windows and $4{,}096$ holdout windows from $210$ episodes. We set aside another $70$ windows that share holdout episodes. \Cref{fig:data-mix} shows family counts before the split. The separate RoboTwin collection is not added to these counts.

\thinparagraph{Action targets and video sampling.}
Mixture-H windows contain 33 synchronized rows with a sliding stride of 16. The first stores source proprioception, and the remaining 32 store absolute bimanual EEF targets (position, 6D rotation, and aperture per arm). We sample video at rows $0,4,\ldots,32$ and resize to $256\times448$, using generated frame~0 as the clean condition. Continuation starts from OpenWAM~$\alpha$ at update $154{,}000$. The absolute EEF targets occupy positions 0--9 and 34--43 of the 80-dimensional action representation, without normalization; unused dimensions are masked.

%% file: sections/appendix_extra.tex
\section{Extended results, settings, and related work}
\label{sec:app-extra}

\subsection{Dense paired-future scores}
\label{sec:app-pub-video}
\Cref{fig:paired-future} reports Echo-RoboWorld's future-frame scores on the AgiBot and expanded WorldArena subsets. Their inputs and scenes differ; the scores characterize the two settings rather than rank datasets.
\input{figures/paired_future_bars}
\FloatBarrier

\subsection{Data and compute scaling}
\label{sec:app-figures}
\thinparagraph{Continuation at fixed updates.}
Starting from the same checkpoint, we vary the number of distinct training windows at fixed updates. The endpoint comparison (\cref{tab:continuation,fig:scaling}) shows lower loss with more data in each family. This comparison differs from the exploratory power laws in \cref{fig:scaling-report}, which summarize the best observed points across updates or data sizes. The largest dataset reaches its best observed loss at the update limit and is excluded from the data-axis fit.

\thinparagraph{Training from scratch at matched compute.}
On the $300\text{k}$-window subset, we vary capacity and optimizer updates under a module- and token-based FLOPs estimate. The smallest model leads at every tested compute budget and lies at the boundary of the capacity grid (\cref{tab:scratch,fig:isoflop}). At matched update counts, video loss is more sensitive to model size than action loss (\cref{fig:action-vs-video}). We fit the scratch and continuation sweeps separately. Both use one seed (42) and share the $4{,}096$-window holdout from $210$ source episodes. The fitted slopes are in-range descriptions, not extrapolations or estimates of a loss floor.

\begin{table}[!htb]
  \centering
  \footnotesize
  \setlength{\tabcolsep}{4.5pt}
  \caption{\textbf{Held-out action loss after $32{,}768$ updates.} Each row compares training set sizes on the same holdout; bold marks the lowest loss.}
  \label{tab:continuation}
  \begin{tabular}{@{}lrrrrr@{}}
    \toprule
    Distinct training windows $N$ & 10,000 & 30,000 & 100,000 & 300,000 & 982,430 \\
    \midrule
    $L_{\mathrm{action,valid}}\;\downarrow$ & 0.02561 & 0.01770 & 0.01038 & 0.00812 & \textbf{0.00781} \\
    AgiBot & 0.01294 & 0.00953 & 0.00588 & 0.00469 & \textbf{0.00450} \\
    RoboCOIN & 0.03016 & 0.02128 & 0.01325 & 0.01045 & \textbf{0.01002} \\
    Galaxea & 0.04881 & 0.03624 & 0.02212 & 0.01765 & \textbf{0.01720} \\
    RoboTwin & 0.05667 & 0.03260 & 0.01446 & 0.01025 & \textbf{0.00984} \\
    \bottomrule
  \end{tabular}
\end{table}

\input{figures/scaling}

\begin{table}[!htb]
  \centering
  \footnotesize
  \setlength{\tabcolsep}{4.5pt}
  \caption{\textbf{Training from scratch at $10^{17}$ proxy FLOPs.} All models use the same $300$k-window subset. Bold marks the lowest loss in each row.}
  \label{tab:scratch}
  \begin{tabular}{@{}lrrrr@{}}
    \toprule
    Trainable parameters (millions) & 113.5 & 280.6 & 574.7 & 1,032.7 \\
    Optimizer updates & 16,327 & 6,571 & 3,189 & 1,780 \\
    $L_{\mathrm{action,valid}}\;\downarrow$ & \textbf{0.01797} & 0.02195 & 0.02472 & 0.02871 \\
    $L_{\mathrm{video}}\;\downarrow$ & \textbf{0.17596} & 0.18633 & 0.19544 & 0.20638 \\
    \bottomrule
  \end{tabular}
\end{table}

\input{figures/isoflop}
\input{figures/action_vs_video}

\subsection{D243 action-response diagnostic}
\label{sec:app-d243}
Few-step students fall short of the $0.5$\,dB threshold on the true-versus-stationary action contrast. \Cref{fig:d243-bars} highlights selected comparisons; \cref{tab:d243-full} reports the student sweep. See \cref{sec:app-card} for the matched intervention protocol.
\input{figures/d243_bars}

\begin{table}[htbp]
  \centering
  \footnotesize
  \setlength{\tabcolsep}{4.5pt}
  \caption{\textbf{D243 action response (16 groups, two seeds).} Scores are in dB. Held-out scores use the 14 groups outside student training. Rows share the same evaluation groups and reference.}
  \label{tab:d243-full}
  \resizebox{\linewidth}{!}{%
  \begin{tabular}{@{}llrrrrr@{}}
    \toprule
    Configuration & Attention & Steps & D243 (95\% CI) & Held-out & $\Delta$ vs.\ ref.\ (95\% CI) & GT PSNR \\
    \midrule
    \texttt{r4\_s500} & VSA & 8 & $+0.003$ [$-0.166$, $+0.115$] & $-0.019$ & Reference & $15.19$ \\
    \texttt{r2\_s500} & VSA & 8 & $+0.009$ [$-0.100$, $+0.098$] & $-0.021$ & $+0.006$ [$-0.052$, $+0.081$] & $15.20$ \\
    \texttt{r2\_s750} & VSA & 8 & $+0.031$ [$-0.080$, $+0.116$] & $+0.005$ & $+0.028$ [$-0.029$, $+0.097$] & $15.19$ \\
    \texttt{r2\_s1000} & VSA & 8 & $+0.054$ [$-0.143$, $+0.249$] & $+0.031$ & $+0.051$ [$-0.040$, $+0.182$] & $15.23$ \\
    \texttt{r2\_s1250} & VSA & 8 & $+0.003$ [$-0.108$, $+0.091$] & $-0.018$ & $-0.001$ [$-0.070$, $+0.079$] & $15.24$ \\
    \texttt{r2\_s1500} & VSA & 8 & $-0.011$ [$-0.165$, $+0.093$] & $-0.030$ & $-0.014$ [$-0.057$, $+0.023$] & $15.20$ \\
    \texttt{a1\_s500} & VSA & 8 & $-0.004$ [$-0.185$, $+0.120$] & $-0.028$ & $-0.007$ [$-0.059$, $+0.043$] & $15.23$ \\
    \texttt{a2\_s1500} & VSA & 8 & $+0.024$ [$-0.103$, $+0.132$] & $-0.019$ & $+0.021$ [$-0.045$, $+0.091$] & $15.18$ \\
    \texttt{a3\_s750} & VSA & 8 & $+0.041$ [$-0.117$, $+0.175$] & $+0.008$ & $+0.038$ [$-0.032$, $+0.115$] & $15.21$ \\
    \texttt{a3\_s1000} & VSA & 8 & $-0.018$ [$-0.134$, $+0.069$] & $-0.044$ & $-0.022$ [$-0.090$, $+0.053$] & $15.22$ \\
    \midrule
    \texttt{r2\_s1000} & VSA & 16 & $+0.056$ [$-0.072$, $+0.145$] & $+0.037$ & $+0.052$ [$-0.002$, $+0.113$] & $14.92$ \\
    \texttt{r2\_s1000} & Dense & 8 & $-0.070$ [$-0.275$, $+0.063$] & $-0.101$ & $-0.073$ [$-0.341$, $+0.154$] & $15.10$ \\
    Turbo $\times1.0$ + \texttt{r2\_s1000} & VSA & 8 & $+0.007$ [$-0.067$, $+0.099$] & $+0.010$ & $+0.004$ [$-0.126$, $+0.160$] & $13.51$ \\
    Turbo $\times0.5$ + \texttt{r2\_s1000} & VSA & 8 & $+0.011$ [$-0.176$, $+0.146$] & $-0.006$ & $+0.008$ [$-0.046$, $+0.067$] & $14.43$ \\
    \bottomrule
  \end{tabular}}
\end{table}

\subsection{EWMBench scorer reference control}
\label{sec:app-ewm-control}
A reference-only pixel scorer check on EWMBench (6 cases, 3 trials each) yields PSNR $19.0934$\,dB and SSIM $0.7806$. This check does not run Echo-RoboWorld. The separate local scene consistency diagnostic yields SceneC $0.8881$ on 12 videos at 1\,Hz.

\subsection{Out-of-domain human-egocentric video}
\label{sec:app-ego-demo}
\Cref{fig:ego-demo} pairs source and predicted frames from EgoVerse, Ego4D, and Action100M. These qualitative examples test image-and-text generation outside the robot domain, without action conditioning.

\input{figures/ego_demo}
\FloatBarrier

\subsection{Extended discussion of related work}
\label{sec:app-related}
\thinparagraph{Backbones and control interfaces.}
Video generation inherits denoising and sampling objectives from diffusion and score-based modeling \citep{diffusion,ddim,improvedddpm,sgm}. Latent diffusion and transformer denoisers make it practical to model high-dimensional observations in a compressed space \citep{ldm,dit}. Flow matching, rectified flow, and scalable interpolant models give related ways to parameterize the transport field \citep{flowmatching,rectifiedflow,sit,sd3}. Our adaptation is closer to parameter-efficient transfer and explicit spatial conditioning than to retraining a generator without a video prior \citep{adapter,lora,controlnet,ipadapter}.

Video diffusion extended denoising to temporal observations, with cascades, latent representations, and masked prediction as alternative designs \citep{videodiffusion,imagenvideo,makeavideo,alignyourlatents,mcvideo}. Phenaki and VideoPoet offer a discrete-token alternative \citep{phenaki,videopoet}. Open video backbones broaden the set of image-and-text references \citep{videocrafter2,hyvideo,opensora,wan2025}. A different line targets interactive video, including systems for game worlds and real-time streaming \citep{gamegenx,matrixgame2,interactivevideosurvey}. EchoWM's first-person camera controls and H3-World's language-to-control interface illustrate why a strong video prior and the interface that steers it should be considered separately \citep{zhang2026echowm,h3world}. Our EEF interface targets hand and gripper motion even when the viewpoint is fixed.

\thinparagraph{Action-conditioned world models.}
Learned latent dynamics support planning and behavior learning from imagined trajectories \citep{worldmodels,planet,dreamer,dreamerv2,dreamerv3}. Pixel-space robot predictors instead make the consequences of candidate actions observable \citep{robotvideopred,visualforesight}. Later work uses text-guided predictions to propose behaviors or adapts large video priors into interactive simulators \citep{videoaspolicy,unisim,videopriorsim}. Embodied models add controls and training biases for manipulation dynamics \citep{enerverse,enerverseac,vidar,roboscape,abotphysworld,bwm}. DreamDojo uses latent actions to bring human video into this training pipeline \citep{gao2026dreamdojo}; other work transfers human video through egocentric VLA pretraining or continuous latent motion \citep{egovla,beingh0,como}. Dianjing instead starts from the H3 prior and studies what adaptation is needed for action-conditioned simulation \citep{dianjing}. This makes the H3 adaptation line a close architectural reference but does not make local video diagnostics comparable to policy outcomes.

WorldGym and WorldEval study learned simulators as policy evaluation environments \citep{worldgym,worldeval,scalableeval,veosim,roboworldsim,gigaworld1}. Ctrl-World and GE-Sim 2.0 use multiple views; ProWorld also predicts proprioceptive feedback \citep{guo2026ctrlworld,gesim2,proworld}. Joint world-action models bring prediction into the policy \citep{gr1,gr2,motus,wamzeroshot,causalwam}; Fast-WAM asks when explicit future prediction is necessary \citep{fastwam}. Our intervention instead tests the generator's response to source actions before training a policy (\cref{sec:app-card}).

\thinparagraph{Where synthetic robot data gets its labels.}
Simulator trajectories can supply native actions and success labels \citep{mandlekar2023mimicgen,chen2025robotwin}. Video-first methods recover actions after generation or verify them through simulator replay \citep{jang2025dreamgen,jiang2026groundeddreamer}. Preserving source actions avoids inferring actions from pixels, but cannot establish that the generated outcome succeeded.

The source trajectory and its labels matter even without generation. Open X-Embodiment, BridgeData V2, DROID, and AgiBot World collect robot experience across setups or tasks \citep{openx,bridge,droid,agibotworld}; bimanual teleoperation platforms, in-the-wild teaching interfaces, and egocentric imitation offer different acquisition paths \citep{act,aloha2,mobilealoha,umit,egomimic}. Egocentric video corpora offer broader observations, but their video alone is not a calibrated EEF target \citep{ego4d,action100m}. This distinction motivates keeping supervision provenance even when sources share a video format.

Downstream consumers also differ. Offline imitation and diffusion policies offer different ways to learn from demonstrations \citep{robomimic,diffusionpolicy}. Scaling up adds generalist visuomotor policies and vision-language-action models \citep{rt1,rt2,octo,openvla,pi0,pi05,scalablebc}. Generative simulation and GigaWorld-0 use synthesis to extend the available training data, while World-Env and WMPO use model rollouts for policy post-training \citep{robogen,gigaworld0,worldenv,wmpo}. The H-pack contract can be inspected independently of those training choices; it does not supply a model-generated reward or assert policy improvement.

\thinparagraph{Evaluating generated video.}
VBench separates visual and motion dimensions, while VBench-2.0 adds intrinsic faithfulness checks \citep{huang2023vbench,vbench2}. WorldModelBench, WorldScore, and WorldMark focus on different aspects of world generation and interaction \citep{worldmodelbench,worldscore,worldmark}. EWMBench, WorldArena, WorldArena 2.0, and WorldOracle add embodied criteria that range from scene preservation to consequences measured against real executions \citep{yue2025ewmbench,shang2026worldarena,worldarena2,duan2026worldoracle}. TriWorldBench specifically probes cross-view consistency \citep{triworldbench}. Our partial local alignment with these public settings is documented in \cref{sec:app-local-vs-official}; local coverage does not imply benchmark equivalence.

Image and video distances answer different questions. LPIPS compares paired perceptual features, whereas FID and FVD compare feature distributions; FVD can also be sensitive to static content \citep{lpips,fid,fvd,fvdcontent}. CLIP, DINO, and JEPA features reflect different representation objectives \citep{clip,dinov2,dinov3,jepa,vjepa,vjepa2}. Flow and point tracking supply complementary motion readouts rather than task judgments \citep{raft,tapir,cotracker}. Success in a task suite such as LIBERO, CALVIN, RLBench, Meta-World, ManiSkill, or RoboCasa requires a separate closed-loop protocol \citep{libero,calvin,rlbench,metaworld,maniskill2,robocasa}. Neither our local video metrics nor our paired action-response probe measures that success.

%% file: figures/paired_future_bars.tex
\begin{figure}[!htbp]
  \centering
  \includegraphics[width=\linewidth]{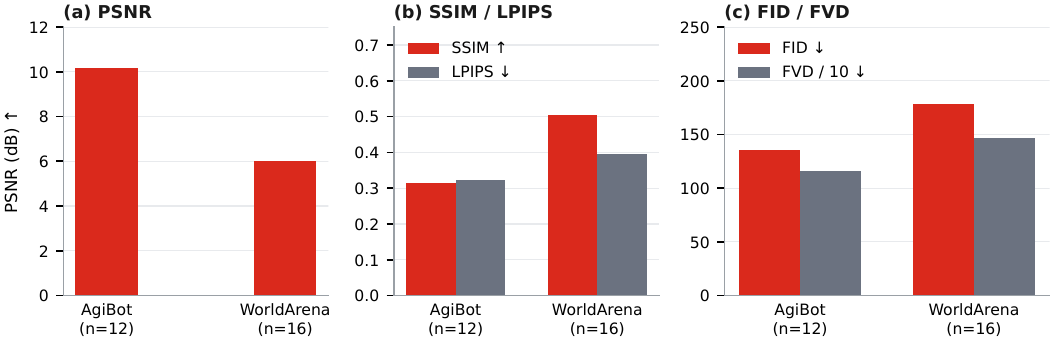}
  \caption{\textbf{Dense paired-future scores for Echo-RoboWorld.}
  AgiBot ($n{=}12$) and expanded WorldArena ($n{=}16$), scored from $0.1$ to $2.4$\,s at 10\,fps.
  (a)~PSNR in dB. (b)~SSIM and LPIPS. (c)~FID and FVD, with FVD divided by 10 for display.}
  \label{fig:paired-future}
\end{figure}

%% file: figures/scaling.tex
\begin{figure}[!htb]
  \centering
  \includegraphics[width=0.88\linewidth]{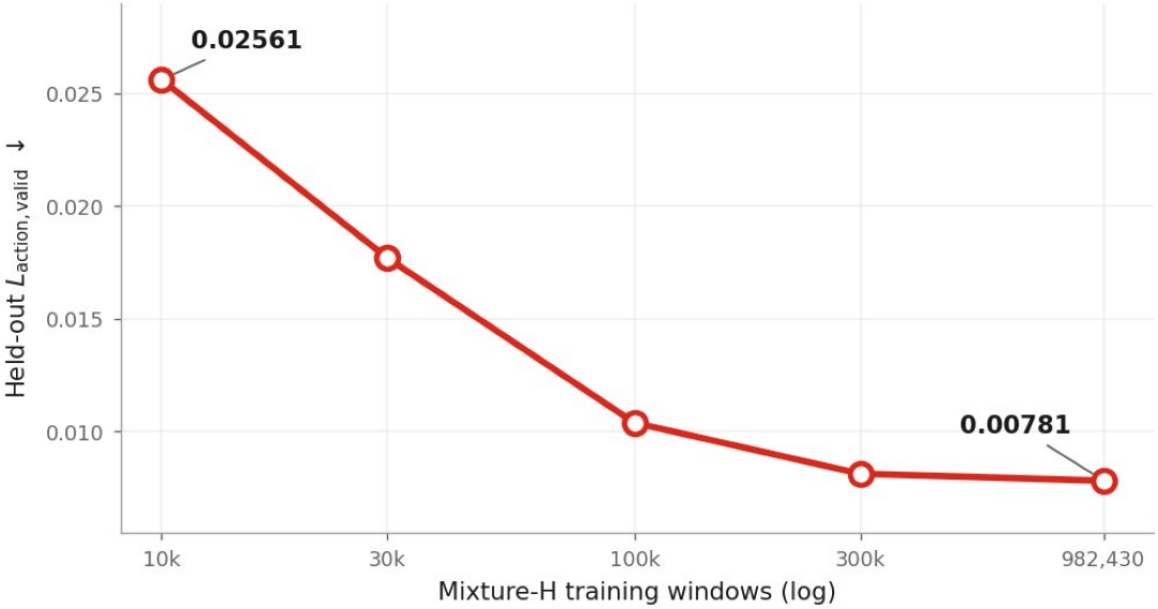}
  \caption{\textbf{Mixture-H continuation at fixed updates.}
  Held-out action loss after $32{,}768$ updates decreases monotonically with distinct training windows. \Cref{tab:continuation} gives the family breakdown.}
  \label{fig:scaling}
\end{figure}

%% file: figures/isoflop.tex
\begin{figure}[!htb]
  \centering
  \includegraphics[width=\linewidth]{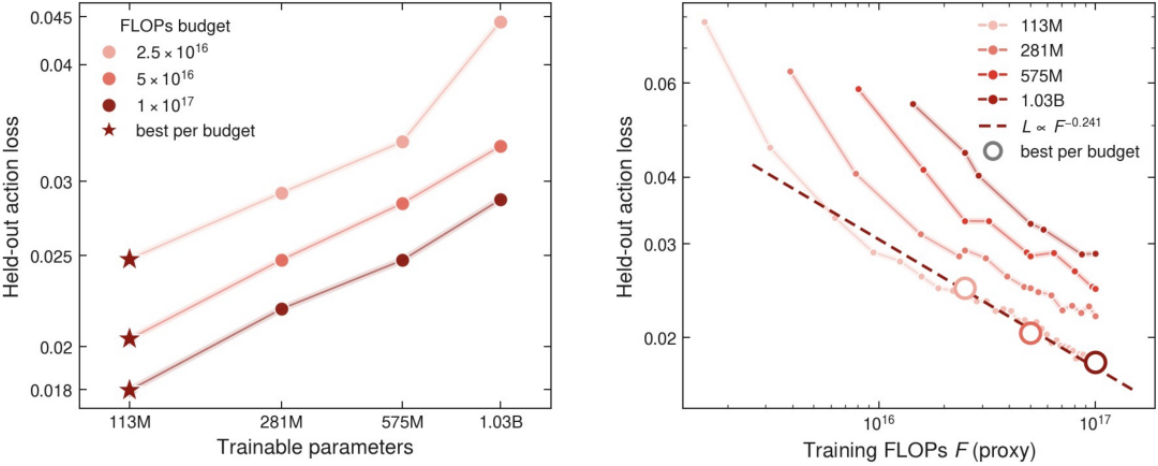}
  \caption{\textbf{Action loss under matched compute budgets from scratch.}
  Left: loss by trainable parameter count at $2.5\times10^{16}$, $5\times10^{16}$, and $10^{17}$ proxy FLOPs. Stars indicate the best model per budget, always the smallest tested.
  Right: an in-range fit to the lower envelope gives $L\propto F^{-0.241}$, where $F$ estimates training FLOPs from modules and tokens. Open circles mark the best model at each budget.}
  \label{fig:isoflop}
\end{figure}

%% file: figures/action_vs_video.tex
\begin{figure}[!htb]
  \centering
  \includegraphics[width=\linewidth]{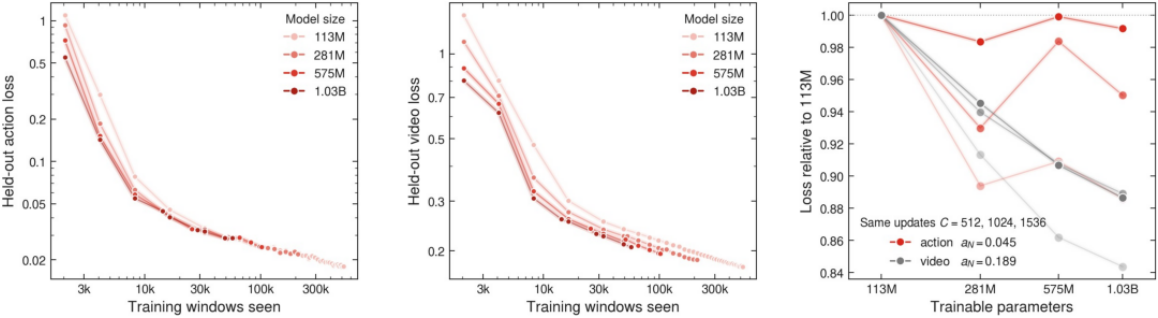}
  \caption{\textbf{Video loss varies more with model size than action loss at matched updates.}
  Left and center: held-out losses versus training windows seen for four independently initialized sizes on the $300$k-window subset.
  Right: losses relative to the smallest model at $C\in\{512,1024,1536\}$, with fitted size exponents $a_N{=}0.045$ for action and $0.189$ for video.}
  \label{fig:action-vs-video}
\end{figure}

%% file: figures/d243_bars.tex
\begin{figure}[!htb]
  \centering
  \includegraphics[width=\linewidth]{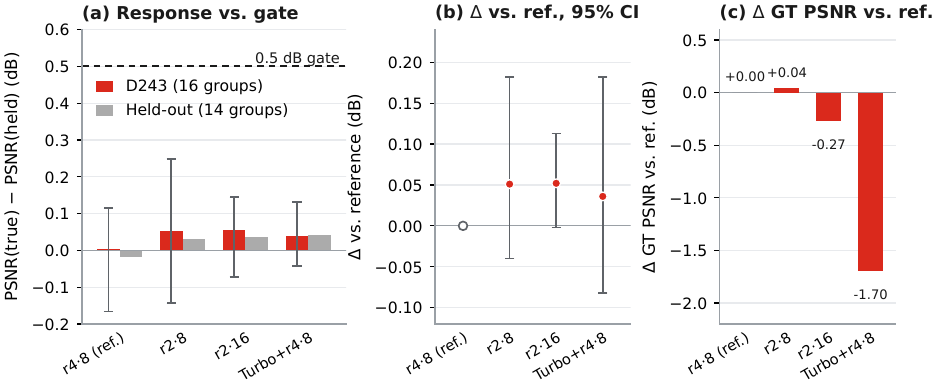}
  \caption{\textbf{Few-step students fall short of the D243 action-response threshold.}
  (a)~True minus stationary PSNR for all groups (red; 95\% intervals) and for groups outside student training (gray); the dashed line marks $0.5$\,dB.
  (b)~Paired change relative to the reference; every 95\% interval crosses zero.
  (c)~Future-frame PSNR change relative to the same reference. Labels identify the students and denoising steps.}
  \label{fig:d243-bars}
\end{figure}

%% file: figures/ego_demo.tex
\begin{figure*}[htbp]
  \centering
  \includegraphics[width=\linewidth]{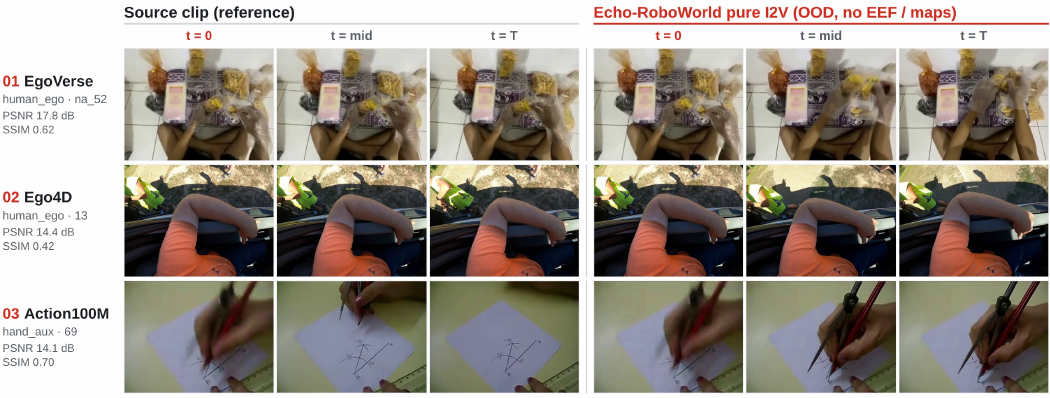}
  \caption{\textbf{Out-of-domain human-egocentric generation.}
  EgoVerse, Ego4D, and Action100M reference frames (left) are paired with generated frames (right) at the start, middle, and end. Generation uses only the initial view and a generic scene prompt. These examples are excluded from training and benchmarks.}
  \label{fig:ego-demo}
\end{figure*}